\documentclass[12pt,journal,compsoc,onecolumn]{IEEEtran}
\usepackage[hidelinks]{hyperref}
\usepackage[cmex10]{amsmath} 
\usepackage{amssymb,amsfonts} 
\usepackage{dblfloatfix} 

\usepackage[ruled,vlined]{algorithm2e}
\usepackage{graphicx}
\graphicspath{{Figures/PDF/}{Figures/PNG/}}

\usepackage{booktabs}
\usepackage{siunitx}
\usepackage{multirow}
\usepackage[numbers,compress]{natbib}
\usepackage{texnames}
\usepackage{bm,bbm}
\usepackage{orcidlink}
\usepackage{amssymb}    
\usepackage{pifont}    
\usepackage{xcolor}     
\newlength{\bibitemsep}
\newlength{\bibparskip}
\let\oldthebibliography\thebibliography
\renewcommand\thebibliography[1]{
  \oldthebibliography{#1}
  \setlength{\parskip}{\bibitemsep}
  \setlength{\itemsep}{\bibparskip}
}

\newcommand{\cmark}{\textcolor{black!60!black}{\ding{51}}}
\newcommand{\xmark}{\textcolor{black}{\ding{55}}}

\title{Augmented Satellite Image Change Detection with Disentangled  Invertible Networks} 
\author{Hichem Sahbi \\
$ $ \\
Sorbonne University, CNRS, LIP6,  F-75005, Paris, France 
 }

\begin{document}
 \maketitle
\begin{abstract}
 This paper introduces a  label-efficient data augmentation framework for satellite image change detection based on disentangled invertible neural networks. To maximize the utility of scarce labeled data, our framework projects bi-temporal imagery from an input (ambient) space into a structured latent space decomposed into three distinct subspaces: \textit{relevant} changes, \textit{irrelevant} variations, and \textit{invariant} scene content. Leveraging exact invertibility and causal conditioning, we introduce two targeted augmentation operators strictly within the change subspaces while preserving the intrinsic scene content: (i) \textit{adversarial perturbation}, which synthesizes hard samples to refine the learned change detection criteria, and (ii) \textit{crossover}, which swaps invariant scene representations across samples to transfer observed changes onto new bi-temporal scenes. Mapping these augmented latent representations back into the ambient space substantially enriches the training distribution while preserving ground-truth labels. Extensive experiments on challenging change detection data demonstrate that our approach outperforms  baselines and related methods.
\end{abstract}
 
 \section{Introduction}

Satellite image change detection aims to identify and map semantic changes occurring over a given geographical area across multi-temporal observations. This task is vital for numerous remote sensing applications, including urban planning, environmental monitoring, and disaster management~\cite{ref4,ref5,ref5v1,refffabc4}.  However, change detection remains highly challenging due to confounding factors (also referred to as irrelevant changes), such as seasonal shifts, atmospheric and radiometric variations, and occlusions~\cite{ref14,ref15,ref17,ref20,refffabc8}. Early change detection algorithms relied on handcrafted criteria, such as image differencing, thresholding, vegetation indices, change vector analysis, and principal component analysis \cite{ref7,ref9,ref11,ref13,ref13v1,ref13v2},  often paired with heavy preprocessing pipelines to calibrate images and correct their radiometric effects.  With the resurgence of deep learning, the field has shifted toward data-driven criteria~\cite{ref21v1,ref21,ref25,ref26,refffabc7,refrefrefICIP2014,ref28,ref27,refffabc3,refffabc0} powered by convolutional neural networks and attention-based models~\cite{chen2022remote, bandara2022transformer}, including graph attention networks~\cite{wang2024position, shuai2022msgatn}, which better isolate semantic changes from irrelevant variations.\\

Despite their representational power, deep learning models depend heavily on large, accurately annotated datasets~\cite{refffabc1,sahbi2021b,refffabc5,refffabc6}. In change detection, acquiring exhaustive labels is costly,   particularly when tailoring criteria to a specific domain expert or accounting for diverse acquisition conditions.  While self-supervised \cite{refff2v1,refff2},  few-shot  \cite{reff45v1,reff45},  and active learning ~\cite{reff1,reff2,reff13,reff16,reff15,reff53,reff12,reff74,reff58,refsahbicvpr2008} reduce annotation overhead, supervised learning directly from ground-truth annotations remains the most practical alternative.  Maximizing the utility of the few available labels---while maintaining robustness against varying imaging and environmental conditions---is therefore critical, making data augmentation \cite{ref27vvv1,ref27vvv2,ref27vvv3,ref27vvv4,ref27vvv5,ref27vvv6,ref27vvv7,ref27vvv8,ref27vvv9} a natural strategy to expand the effective sample size.   Most existing data augmentation strategies for change detection and remote sensing operate directly in the ambient input space—through pixel-level mixing (CutMix, MixUp, etc.),  patch swapping, or spectral band dropping~\cite{yang2018dropband, yun2019cutmix, duan2024exchange, huang2023background, shu2024cutmix, buslaev2020albumentations, zheng2021change, zhang2018mixup, harris2020fmix, wei2024adaaug, zhao2025glogsemifnet}—and implicitly assume that linear interpolations or pixel-level combinations remain within the manifold enclosing  images---an assumption that rarely holds for complex, high-dimensional bi-temporal satellite imagery.  Even when moved to a learned Euclidean latent space~\cite{peng2025perturbation}, existing approaches generally perturb or interpolate the entire latent space;  because relevant changes, irrelevant variations, and intrinsic scene content are deeply entangled, global manipulations---such as holistic mixing or perturbation---may generate {\it change-inconsistent}  augmented samples. Effective latent-space augmentation thus requires a well-disentangled representation prior to manipulation, alongside a bijective mapping between the ambient and latent spaces to ensure faithful reconstruction.\\

In this paper, we introduce a data augmentation framework for change detection based on disentangled invertible networks. As a first contribution, we design a bijective architecture that decomposes bi-temporal representations into three distinct latent subspaces: \textit{relevant} changes, \textit{irrelevant} variations, and \textit{invariant} scene content. Our framework enables targeted augmentations strictly within the change subspaces while leaving the intrinsic scene content invariant.  Leveraging this architecture,  and as a second contribution, we propose two complementary latent augmentation operators: (i) \textit{adversarial perturbation}, which synthesizes challenging samples that push the decision boundaries of the learned change detection criteria to improve robustness during subsequent retraining, and (ii) \textit{crossover}, which swaps invariant latent representations across distinct samples to synthesize novel combinations of observed changes and scenes. Mapping these perturbed and recombined latent representations back into the ambient space transfers observed changes onto new bi-temporal scenes, substantially enriching the training distribution while preserving ground-truth labels. Extensive experiments conducted on challenging satellite image change detection data demonstrate that our approach significantly outperforms the related work.

\section{Our Change Detection Framework}

Let $\mathcal{I}_r = \{p_1,\dots,p_n\}$ and $\mathcal{I}_t = \{q_1,\dots,q_n\}$ denote bi-temporal, co-registered reference and test satellite images acquired at instants $t_0$ and $t_1$, respectively. These images are partitioned into aligned, non-overlapping patch pairs $x_i = (p_i, q_i)$, with $p_i, q_i \in \mathbb{R}^d$ and binary change labels $y_i \in \{-1,+1\}$ ($+1$ indicating change). Our objective is to learn a change-detection criterion that classifies any  given bi-temporal pair $x=(p, q)$ via an invertible encoder--decoder graph attention architecture (detailed below). Because exhaustive manual annotation of change and no-change pairs is prohibitive,  this architecture must sustain high discriminative accuracy under a frugal annotation regime.\\

As shown subsequently, we design an invertible encoder--decoder network that progressively maps images from a highly nonlinear input (ambient) space into a well-structured latent space. First, this latent space disentangles task-relevant changes from both irrelevant variations and intrinsic scene content, allowing change-detection criteria to focus exclusively on the {\it relevant} latent subspace. Second, it simplifies the manipulation of data lying on complex nonlinear manifolds: samples are projected into the latent space, transformed via simple augmentation operations (including  unary and binary operations),  and mapped back by a decoder that strictly inverts the encoder (see Figs. 1-2). Combined with the decoder's  stability (as shown later in this section), this framework enables highly nonlinear data augmentations along arbitrarily complex manifolds---making manifold exploration more tractable while improving the accuracy of retrained change detectors. The next two subsections detail this core contribution.

\subsection{Our Disentangled Invertible Architecture}\label{invertible}

Let $X$ denote a random variable standing for bi-temporal patch pairs (reference and test acquisitions) drawn from an existing but unknown (and intractable) probability distribution $P_X$ over an ambient space $\mathcal{X} \subseteq \mathbb{R}^d$. Rather than operating directly in $\mathcal{X}$---where non-Euclidean geometry and nonlinear variations complicate both inference and data augmentation---we seek a diffeomorphism $f : \mathcal{X} \to \mathcal{Z}$ that maps $P_X$ into a structured Euclidean latent space $\mathcal{Z} \subseteq \mathbb{R}^d$, yielding a tractable representation $Z = f(X)$. In this disentangled space, augmentation transformations can be applied directly and mapped back to the ambient manifold via $f^{-1}$.\\ 

\begin{figure}[htbp]
    \centering
    \includegraphics[width=0.8\textwidth]{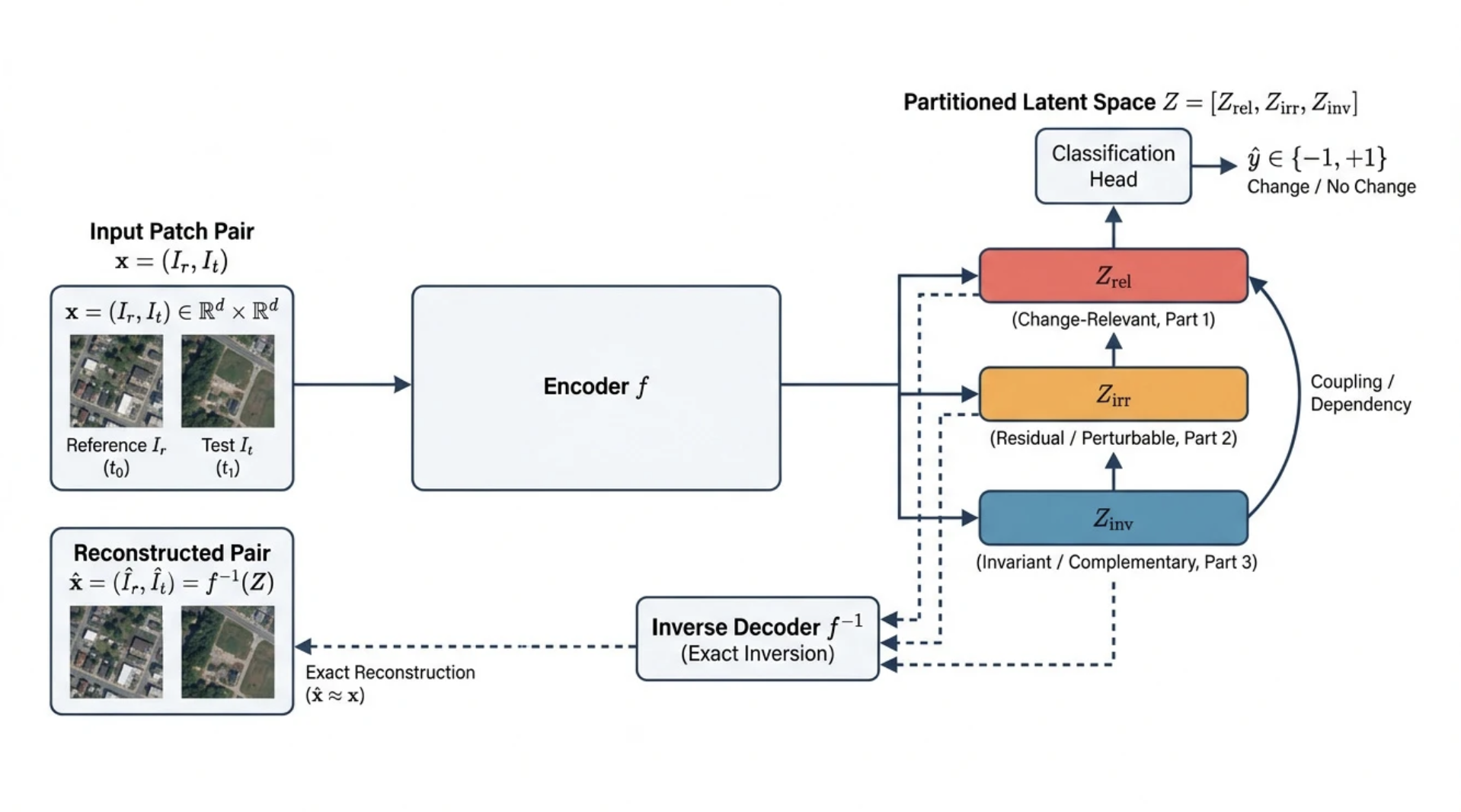} 
    \caption{Overview of the encoder-decoder architecture for change detection. Input patch pairs are mapped to a disentangled latent representation $Z=[Z_{\mathrm{rel}}, Z_{\mathrm{irr}}, Z_{\mathrm{inv}}]$ comprising relevant, irrelevant, and invariant components, with only $Z_{\mathrm{rel}}$ fed into the classification head.}
    \label{fig:my_label}
\end{figure}

\noindent \textbf{Disentangled latent space.} Our design principle constrains the latent representation $Z=f(X)$ into three complementary semantic subspaces, $Z=[Z_{\mathrm{rel}}, Z_{\mathrm{irr}}, Z_{\mathrm{inv}}]$: here, $Z_{\mathrm{rel}}$ and $Z_{\mathrm{irr}}$ capture relevant and irrelevant change representations, respectively, while $Z_{\mathrm{inv}}$ encodes the invariant (intrinsic) scene content. As illustrated in Fig.~\ref{fig:my_label}, this design also models the causal dependencies among these subspaces. Specifically, relevant changes $Z_{\mathrm{rel}}$ depend ({\it not only}) on the intrinsic scene content $Z_{\mathrm{inv}}$, but also on irrelevant variations $Z_{\mathrm{irr}}$: for instance, flash-rain flooding (relevant change) depends jointly on local topography (intrinsic content) and cloud cover (irrelevant variation), making flooding far less plausible under clear skies or on elevated terrain.\\

\noindent As shown in Fig.~\ref{fig:my_label}, our weight-tied, invertible encoder--decoder architecture comprises an encoder $f$ built from two spatial message-passing and convolution blocks, followed by a temporal attention block equipped with a hierarchical cross-subspace conditioning mechanism (where $Z_{\mathrm{inv}}$ conditions $Z_{\mathrm{irr}}$, and {\it both} condition $Z_{\mathrm{rel}}$). All layers employ invertible LeakyReLU activations. The decoder $f^{-1}$ strictly inverts the encoder by reversing the stage order, applying the inverse LeakyReLU activation, inverting  the orthogonal mixing operators (by  transposing them), and algebraically inverting the hierarchical conditioning  definition of $Z$.\\

\indent Let us subsume $f$ under an $L$-layer neural network $f_{\theta}$, where $\theta = \{W_1, \dots, W_L\}$ collects the layer weight matrices with $W_\ell \in \mathbb{R}^{d_{\ell-1}\times d_\ell}$, and $d_\ell$ is the output dimension of the $\ell$-th layer. For notational brevity,  and unless otherwise stated,  we henceforth omit $\theta$ and write the $\ell$-th layer of $f$ as $\phi_\ell = g_\ell(W_\ell^\top \phi_{\ell-1})$ for $\ell \in \{1, \dots, L\}$, with $\phi_0 = X$, where $g_\ell$ is the LeakyReLU  activation   and bias terms are omitted without loss of generality.   Considering the aforementioned architecture,  and in order to design the disentangled latent representation $Z=[Z_{\mathrm{rel}}, Z_{\mathrm{irr}}, Z_{\mathrm{inv}}]$  we consider the  loss     
\begin{equation} 
\hspace{-0.14cm} \min_{\theta} \;  \mathcal{L}_{\mathrm{CE}}\!\left(h_{\mathrm{cls}}\!\left(\Delta Z_{\mathrm{rel}}\right), y\right)
+ \lambda \, \mathcal{L}_{\mathrm{INV}}\!\left(f^{-1}\!\left(0, 0, Z_{\mathrm{inv}}\right), X\right),
\end{equation}

\noindent here $ \lambda =100$  in practice,   $h_{\mathrm{cls}}$ is a classification head,   and $\mathcal{L}_{\mathrm{CE}}$ is the cross-entropy loss on bi-temporal differences $\Delta Z_{\mathrm{rel}} = (Z_{\mathrm{rel}}^{(t_1)} - Z_{\mathrm{rel}}^{(t_0)})$,  driving discrimination between change and no-change. Letting $\hat{X}_{\mathrm{inv}} = f_{\theta}^{-1}\!\left([0, 0, Z_{\mathrm{inv}}]\right)$ denote the reconstruction obtained by zeroing $(Z_{\mathrm{rel}}, Z_{\mathrm{irr}})$ and decoding only $Z_{\mathrm{inv}}$, the term $\mathcal{L}_{\mathrm{INV}}\big (\hat{X}_{\mathrm{inv}}, X\big)$ is defined as $ \big\| \hat{X}_{\mathrm{inv}}^{(t_1)} - \hat{X}_{\mathrm{inv}}^{(t_0)} \big\|_2^2
+ \big\| \hat{X}_{\mathrm{inv}} - X \big\|_2^2$,   
where the first  part  penalizes  drift across bi-temporal acquisitions,   and the second one  anchors $\hat{X}_{\mathrm{inv}}$ to the original bi-temporal images  $X$;   under the constraint that $f$ is  invertible,  this loss {\it transfers}  the residual (irrelevant   changes)  into $Z_{\mathrm{irr}}$.  \\

\noindent {\bf Invertibility \& Stability.}  Provided that every weight matrix $W_\ell \in \theta$ is invertible and all activation functions $\{g_\ell\}_{\ell=1}^L$ are bijective (such as LeakyReLU), the resulting network $f$ with equidimensional layers ($d_0 = d_1 = \dots = d_L = d$)\footnote{When layer dimensions differ,   a simple trick consists in adding fictitious dimensions  to match any targeted $d$.} defines a global bijection. This bijectivity is doubly advantageous: first, it simplifies data augmentation by shifting operations from the nonlinear ambient space to the structured latent space; second, the  invertibility of $f$ ensures that latent-space augmentations, once mapped back via $f^{-1}$, remain consistent with the ambient data distribution $P_X$ and its underlying manifold.  \\

Beyond exact invertibility,   our   bi-directional (encoder-decoder) stability follow directly from orthogonality of the weights in $\theta$; this is obtained thanks to  Cayley parameterization \cite{helfrich2018orthogonal}.   Specifically, for each layer $\ell$, parameterizing $W_\ell$ as $(I + A_\ell)^{-1}(I - A_\ell)$ using a skew-symmetric matrix $A_\ell = \tilde{A}_\ell - \tilde{A}_\ell^\top$ yields an orthogonal $W_\ell$,   $\|W_\ell\|_2 = \|W_\ell^\top\|_2 = 1$ and well-conditioned inverse blocks ($W_\ell^{-1} = W_\ell^\top$) without matrix-inversion blow-up; pairing these orthogonal operators with a two-slope LeakyReLU activation---whose positive and negative slopes are slightly different---keeps both $f$ and $f^{-1}$ nonlinear and  bi-Lipschitz continuous  so that perturbations  of $Z$ (augmentations  in section~\ref{aug}) remain in-manifold when mapped back via $f^{-1}$. \\

 \begin{figure}[htbp]
    \centering
  \includegraphics[width=0.8\textwidth]{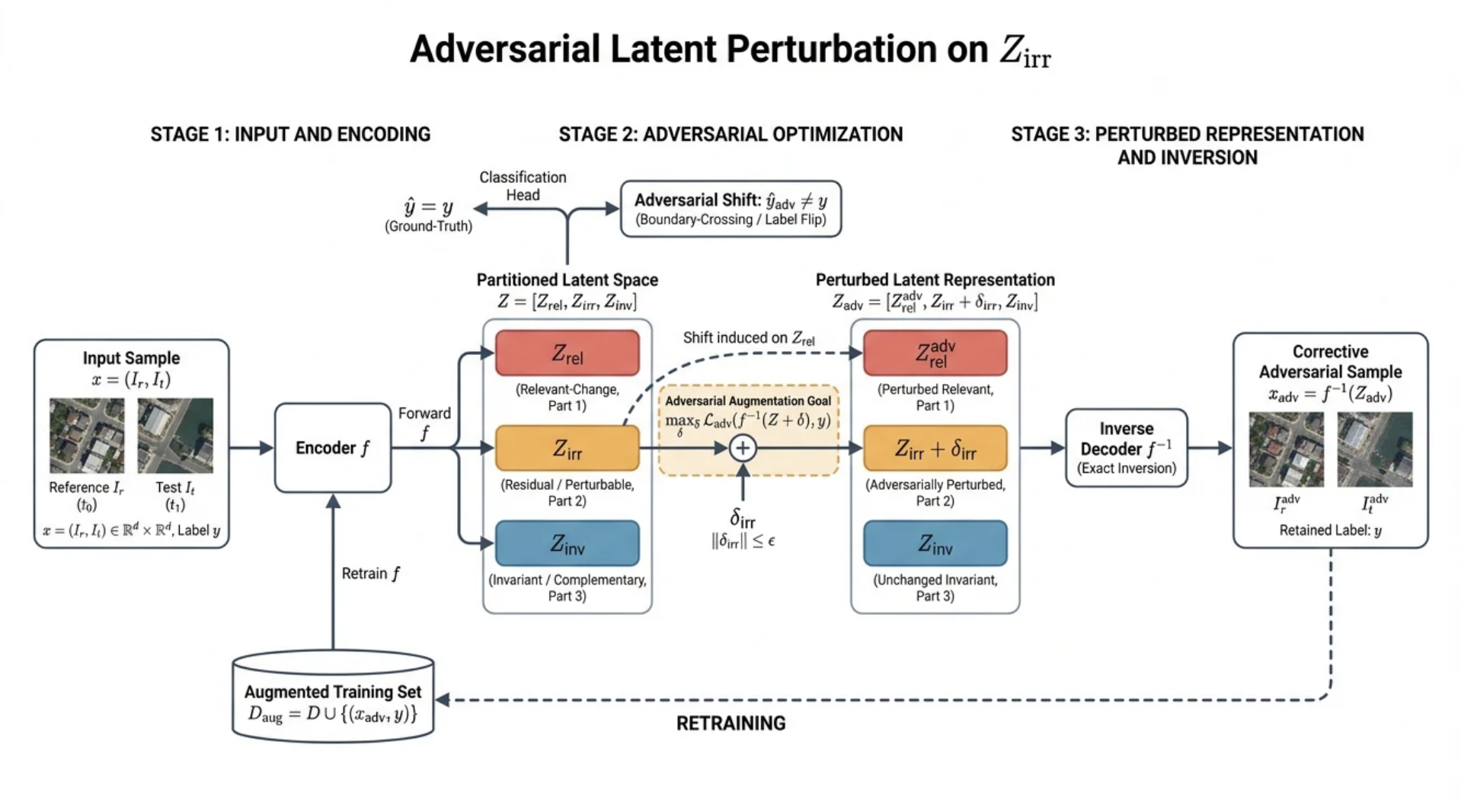} \\ \includegraphics[width=0.8\textwidth]{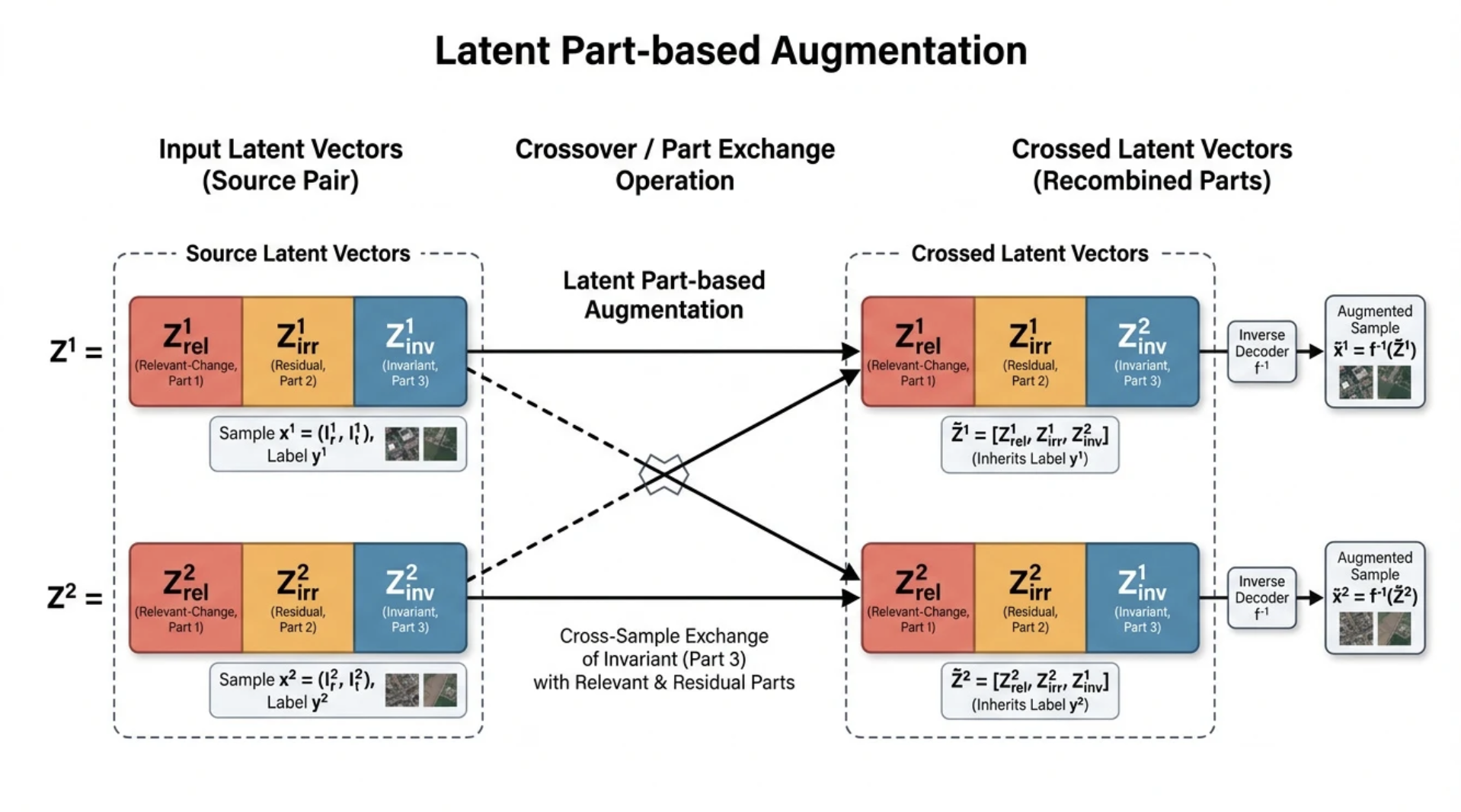}
\caption{Overview of the proposed latent-space augmentations.  \textbf{(Top) Perturbation augmentation:} After disentangling the latent space into relevant, irrelevant, and invariant components, slight adversarial perturbations are learned and applied solely to the irrelevant components to trigger misclassifications. \textbf{(Bottom) Crossover augmentation:} Relevant and irrelevant components are swapped between two disentangled patch pairs. In both augmentations, the modified latent representations are inverted back to the ambient space and added to the training set to retrain and further enhance the encoder-decoder network and classification head.}
    \label{fig:my_label3}
\end{figure}

\subsection{Augmentation}\label{aug}
Considering the aforementioned architecture design,  we introduce two latent augmentation operators (adversarial perturbation and crossover) that mutate and recombine vectors in $Z = [Z_{\mathrm{rel}}, Z_{\mathrm{irr}}, Z_{\mathrm{inv}}]$ prior to  map  them back to the ambient space $\mathcal{X}$ via $f^{-1}$.\\

\noindent \textbf{Adversarial.} To augment  training data  with  counterfactual samples   without corrupting their  intrinsic content,   we  apply  an optimal perturbation $\delta_{\mathrm{irr}}^{\star}$ on  $Z_{\mathrm{irr}}$ with 
$\delta_{\mathrm{irr}}^{\star}=\displaystyle {\displaystyle \textrm{argmax}}_{\|\delta_{\mathrm{irr}}\| \le \epsilon} \; \mathcal{L}_{\mathrm{CE}}\big(h_{\mathrm{cls}}\big(\Delta\tilde{Z}_{\mathrm{rel}}(\delta_{\mathrm{irr}})\big), y\big) - \beta \, \|\delta_{\mathrm{irr}}\|_2^2$, where $\tilde{Z}_{\mathrm{rel}}(\delta_{\mathrm{irr}})$ denotes the re-evaluated latent representation induced by shifting $Z_{\mathrm{irr}}$ by $\delta_{\mathrm{irr}}^{\star}$ under the  conditioning of latent vectors in $Z$ (see Fig.~\ref{fig:my_label3},  top). Inverting these perturbed representations back to the ambient domain yields $X_{\mathrm{adv}} = f^{-1}\big( [\tilde{Z}_{\mathrm{rel}}(\delta_{\mathrm{irr}}^{\star}),\, Z_{\mathrm{irr}} + \delta_{\mathrm{irr}}^{\star},\, Z_{\mathrm{inv}}]\big)$ that challenges the most the current classifier head,   eventually enhancing that  classifier after retraining.  Note that each  resulting pair $(X_{\mathrm{adv}}, y)$ is  appended to the augmented training set,  and this serves a dual role: on  the one hand,  an  instance  whose inferred label diverges from the ground truth ($\hat{y}_{\mathrm{adv}} \neq y$) reveals decision-boundary uncertainty where introduced irrelevant variations erroneously flip the classifier prediction.  On the other hand,   label-consistent instances ($\hat{y}_{\mathrm{adv}} = y$) are also kept as they further populate {\it sparsely sampled regions} of the  manifold supporting $P_X$.\\

\noindent \textbf{Crossover.} To complement adversarial augmentation,  we introduce a binary crossover operator that exchanges latent factors across training samples (Fig.~\ref{fig:my_label3}, bottom). Given two distinct pairs $(X_i, y_i)$ and $(X_j, y_j)$ with disentangled representations $Z_i = [Z_{\mathrm{rel},i}, Z_{\mathrm{irr},i}, Z_{\mathrm{inv},i}]$ and $Z_j = [Z_{\mathrm{rel},j}, Z_{\mathrm{irr},j}, Z_{\mathrm{inv},j}]$, we swap their invariant scene representations $Z_{\mathrm{inv}}$ while retaining their respective change representations $(Z_{\mathrm{rel}}, Z_{\mathrm{irr}})$, forming $\tilde{Z}_i = [Z_{\mathrm{rel},i}, Z_{\mathrm{irr},i}, Z_{\mathrm{inv},j}]$ and $\tilde{Z}_j = [Z_{\mathrm{rel},j}, Z_{\mathrm{irr},j}, Z_{\mathrm{inv},i}]$. Since $Z_{\mathrm{rel}}$ and $Z_{\mathrm{irr}}$ are conditioned on $Z_{\mathrm{inv}}$, substituting $Z_{\mathrm{inv}}$ requires re-evaluating the dependent factors to yield mutually consistent latent vectors $\bar{Z}_i$ and $\bar{Z}_j$. We then map these updated representations back to the input space via $\tilde{X}_i = f^{-1}(\bar{Z}_i)$ and $\tilde{X}_j = f^{-1}(\bar{Z}_j)$, adding the resulting pairs $(\tilde{X}_i, y_i)$ and $(\tilde{X}_j, y_j)$ to the augmented training set. Ultimately, this transfers observed relevant and irrelevant changes onto new bi-temporal scenes, expanding training diversity while each synthesized sample inherits its ground-truth label from the source of $Z_{\mathrm{rel}}$.

\section{Experiments}

Change detection experiments were conducted on the Jefferson dataset, comprising 2200 non-overlapping patch pairs.
Each processed patch pair  is extracted  from registered (bi-temporal) GeoEye-1 satellite images of Jefferson, Alabama. These images, acquired in 2010 and 2011 with a spatial resolution of 1.65 meters per pixel, exhibit various changes, including those caused by tornadoes (e.g.,  building destruction), as well as numerous no-change instances (including irrelevant ones such as cloud cover). The ground truth labels reveal a severe class imbalance, with 2136  negative (no/irrelevant change) pairs and only 64 positive (relevant change) pairs, indicating that over 97\% of the area exhibits no change. This high class imbalance poses a significant challenge for accurately identifying relevant changes. In our experiments,  80\% of the dataset was used for training, while the remaining was reserved for evaluation.  Due to the highly imbalanced class distribution, we show model performance using the mean (balanced) Average Accuracy  (mAA or simply referred to as accuracy) on the evaluation set.   Higher  mAA values indicate better performance.   In order to classify these patch pairs as change / no-change,  we use the classification head built on top of our  invertible  network,   as  already detailed in section~\ref{invertible}. \\
 
 \begin{table}[htbp]
    \centering
\caption{Ablation study evaluating our adversarial perturbation and crossover augmentations across different spaces (ambient vs. latent) and disentanglement (\textsc{Disentg}), both individually and combined. The best performance is achieved when combining the latent space with disentanglement.  In this table,  NA stands for not applicable.}
    \label{tab:augmentation_methods}
  \resizebox{0.65\textwidth}{!}{
   \begin{tabular}{llccl}
        \toprule
        \textbf{Method} & \textbf{Space} & \textbf{Disentg.} & \textbf{Accuracy  (\%)}  & \textbf{Config}  \\
        \midrule   
          \multirow{2}{*}{Baselines (No Augmentation)}     & NA  & \xmark &    68.41 & \#1  \\
                                                         & NA  &  \cmark  &   72.37  & \#2    \\   
                                                          \hline 
   \multirow{4}{*}{Adversarial}     & Ambient  &  \xmark &   83.91   & \#3   \\
                                                         & Ambient & \cmark    &  80.07   & \#4  \\   
                                                            & Latent  &   \xmark &   72.37   & \#5   \\
                                                         & Latent & \cmark    &     83.68    & \#6  \\   

                                                       \hline 
   \multirow{4}{*}{Crossover}     & Ambient &   \xmark &    85.65   & \#7   \\
                                                         & Ambient & \cmark    &   91.35  & \#8  \\   
                                                            & Latent  &  \xmark &  67.24     & \#9  \\
                                                         & Latent & \cmark    &    93.33    & \#10    \\   
                                                       \hline 
   \multirow{4}{*}{Crossover+Adversarial}     & Ambient &   \xmark &    92.41 & \#11   \\
                                                         & Ambient & \cmark    &  91.70   & \#12\\   
                                                            & Latent  &  \xmark &    91.35    & \#13\\
                                                         & Latent & \cmark    &   \bf95.32  & \#14     \\   
        \bottomrule
    \end{tabular}}\label{tab:ablation2}
\end{table}

\noindent \textbf{Model analysis and ablation.} Table~\ref{tab:ablation2}  evaluates the impact of each component in our proposed augmentation framework. First, applying data augmentation consistently improves performance over the unaugmented baselines (configs~\#1--2 vs.~\#3--14). Second, the table isolates the effects of the augmentation space (ambient vs.~latent), latent disentanglement (enabled vs.~disabled), and the augmentation operators (adversarial perturbation and crossover, applied individually or jointly). Combining both operators within a disentangled latent space achieves the highest accuracy  (config~\#14 vs.~\#10 and~\#6). Enabling latent disentanglement also globally benefits each operator individually, yielding a substantially larger gain for crossover than for adversarial perturbation (config~\#10 vs.~\#6), as well separated latent factors prevent scene-swapping from corrupting semantic changes. Conversely, the impact of latent disentanglement is marginal when augmentations are performed in the ambient space (configs~\#4, \#8, \#12 vs.~\#3, \#7, \#11);  as pixel-level mixing and perturbations are applied directly to the  inputs,  they distort the underlying data manifold and introduce off-manifold inputs, rendering the  benefit of a disentangled latent representation globally  ineffective.\\
\begin{table}[htbp]
    \centering
\caption{Performance comparison between our best configuration (from Table~\ref{tab:ablation2}) and related augmentation methods, including noise perturbation across varying amplitudes ($\delta$), Channel Drop, standard and Change CutMix, and MixUp.  In this table, the best method is shown in bold  while  the second best underlined.}
    \label{tab:augmentation_methods}
  \resizebox{0.65\textwidth}{!}{
   \begin{tabular}{lc}
        \toprule
        \textbf{Comparative methods} &  \textbf{Accuracy  (latent vs.  ambient)} \\
        \midrule   
        Perturbation ($\delta=0.01)$            &  80.07 / 83.68      \\
        Perturbation ($\delta=0.10)$            &    82.86 / 86.47   \\
        Perturbation ($\delta=1.00)$            &   81.32 / 90.06    \\
        Channel Drop            &   77.26 / 82.98   \\
              Standard CutMix          &     84.25  / 89.15  \\
        Change CutMix        &   54.63  / 75.27    \\
        MixUP           &   \underline{93.44} / {\bf92.06}    \\

                                                      \hline 
   \multirow{1}{*}{Crossover+Adversarial  (Our best) }      &   {\bf95.32} /  \underline{91.70}      \\   
        \bottomrule
    \end{tabular}}\label{fig:compare2}
\end{table}

\noindent \textbf{Comparison.} Table~\ref{fig:compare2} compares our best augmentation setting (crossover + adversarial) against related state-of-the-art augmentation methods applied in either the ambient or latent space. These baselines span two groups---unary operations applied to individual samples and binary operations that combine pairs of samples---and include: (i)~\emph{Perturbation}, a unary method \cite{peng2025perturbation} that disrupts individual samples using additive zero-mean isotropic Gaussian noise of magnitude $\delta \in \{0.01, 0.10, 1.00\}$ to probe local  stability; (ii)~\emph{Channel Drop}, a unary method \cite{yang2018dropband}   that randomly zeroes out feature channels to regularize feature co-adaptation; (iii)~\emph{Standard CutMix}, a binary method \cite{yun2019cutmix}  that splices a  region  from one bi-temporal sample onto the corresponding region of another to promote  diversity;  (iv)~\emph{Change CutMix}, a variant \cite{duan2024exchange}  that extracts crops from the post-change image (of confirmed change pairs) and pastes them into other (target) scenes to obtain new changes,  and also directly counteract class imbalance; and (v)~\emph{MixUp}, a binary method \cite{huang2023background}  that forms synthetic pairs via weighted linear combinations of two samples under an assumed linear label-inheritance rule.   From the results shown in Table II,  we observe a clear extra gain of our proposed method against this related work particularly when applying our augmentations on  the disentangled latent space. 

 \section{Conclusion} 
 In this work, we addressed label scarcity in satellite image change detection through a disentangled invertible data augmentation framework.  By decomposing bi-temporal representations into distinct latent subspaces---separating relevant semantic changes and irrelevant variations from invariant scene content---our bijective architecture enables controlled, semantically meaningful augmentations. Through adversarial perturbations that challenge  decision boundaries and a  crossover operator that combines  observed changes with novel scenes, our method expands the effective training distribution without violating the underlying image manifold.   Experiments  across challenging data  confirm substantial gains over baseline and related comparative augmentation methods. Future work will explore extending this disentangled generative mechanism to multi-temporal time series and other change detection scenarios.

\end{document}